\pdfoutput=1
\documentclass[11pt]{article}

\usepackage[T1]{fontenc}
\usepackage[utf8]{inputenc}
\usepackage{lmodern}
\usepackage[a4paper,margin=2.5cm]{geometry}
\usepackage{amsmath,amssymb}
\usepackage{graphicx}
\usepackage{booktabs}
\usepackage{array}
\newcolumntype{L}[1]{>{\raggedright\arraybackslash}p{#1}}
\usepackage{multirow}
\usepackage{xcolor}
\usepackage{microtype}
\usepackage[numbers,sort&compress]{natbib}
\usepackage[hidelinks]{hyperref}
\usepackage[capitalise,nameinlink]{cleveref}
\usepackage{caption}
\newcommand{\dil}{\delta}
\newcommand{\ero}{\varepsilon}
\newcommand{\mm}{\,\mathrm{mm}}
\newcommand{\cmc}{\,\mathrm{cm}^3}
\DeclareMathOperator*{\argmax}{arg\,max}

\title{Registration-Based Detection of Craniectomy Defects and\\
Patient-Specific Cranioplasty Implant Design from\\ Pre- and Post-operative CT}

\author{%
  Mouhammed Soliman$^{1,*}$ \quad Oguzhan K\"urt\"ul$^{2}$ \quad Paul Vincent Naser$^{3}$\\
  Klaus H. Maier-Hein$^{4}$ \quad Maximilian Fischer$^{4}$\\[4pt]
  {\small $^{1}$Saarland University, Saarbr\"ucken, Germany}\\
  {\small $^{2}$Heidelberg University, Heidelberg, Germany}\\
  {\small $^{3}$Department of Neurosurgery, Heidelberg University Hospital, Heidelberg, Germany}\\
  {\small $^{4}$Division of Medical Image Computing, German Cancer Research Center (DKFZ),}\\
  {\small Heidelberg, Germany}\\[6pt]
  {\footnotesize $^{*}$Corresponding author: M.~Soliman, \texttt{moso00001@stud.uni-saarland.de}}\\
  {\footnotesize O.~K\"urt\"ul, \texttt{oguzhan.kuertuel@stud.uni-heidelberg.de}}\\
  {\footnotesize K.~H.~Maier-Hein, \texttt{k.maier-hein@dkfz-heidelberg.de}}\\
  {\footnotesize M.~Fischer, \texttt{maximilian.fischer@dkfz-heidelberg.de}}
}

\date{}

\begin{document}
\maketitle

\begin{abstract}
After a decompressive craniectomy the missing piece of skull must eventually be replaced, either
by the patient's own stored bone flap or by a patient-specific implant. Both routes need an
accurate three-dimensional description of the defect. Designing the implant depends on it, and
so does assessing the bone flap over its whole volume rather than at a few hand-picked
points. Many patients already have a computed tomography (CT) scan from before surgery, in which
the skull is intact. We present an automatic, training-free pipeline that recovers the craniectomy
defect from paired pre- and post-operative CT and converts it into a watertight implant model,
with quantitative verification on a phantom and a feasibility demonstration in one clinical case.
The pipeline (i) corrects gantry tilt and removes the scanner headrest, (ii) aligns the
two scans with a rigid registration that is initialised by a global rotation search and refined
with the defect masked out, (iii) extracts the defect by morphologically cleaned subtraction, and
(iv) applies implant design rules (edge clearance, single piece, minimum thickness) before
exporting a watertight surface mesh in scanner coordinates. A symmetry-based reconstruction that
needs only the post-operative scan serves as a cross-check and as a fallback. On a synthetic head
phantom with known ground truth and seven simulated head motions of $5$--$30^\circ$, the defect was
recovered with a Dice coefficient of $0.991$ in every case, a registration error of at most
$0.2\mm$, and a 95th-percentile Hausdorff distance equal to the $1\mm$ grid resolution. Baselines
without registration, or with a single rigid pass but without head masking and component selection,
reached $0.34$ and $0.74$. On a clinical
pre-/post-operative CT pair with a $29.8^\circ$ head rotation, intact-bone overlap after
registration was $0.966$ (95th-percentile surface distance $0.5\mm$). The pipeline produced a
single $71.8\cmc$ defect and a watertight $68.7\cmc$ implant, whereas an earlier deformable
approach had produced a $130.8\cmc$ defect contaminated by artefacts.
\end{abstract}

{\raggedright\noindent\textbf{Keywords:} cranioplasty, craniectomy, image registration, computed tomography,
patient-specific implant, defect reconstruction, bone flap\par}

\section{Introduction}
\label{sec:intro}

Decompressive craniectomy removes part of the skull to relieve raised intracranial pressure after
traumatic brain injury, malignant ischaemic stroke or haemorrhage~\cite{kolias2013}. Once the
swelling has resolved, the skull is closed again in a cranioplasty. The preferred option is the
patient's own bone flap, which is stored frozen in the meantime. When that is not possible, a
synthetic patient-specific implant is used.

Both options call for a precise three-dimensional (3D) model of the missing bone. For synthetic
implants this model \emph{is} the design target: the implant must follow the curvature of the
skull and meet the remaining bone along the whole defect border. For autologous cranioplasty, the
re-implanted flap can resorb (\emph{aseptic bone necrosis}). In a retrospective study of
$100$ patients, $21\%$ required surgical treatment for necrosis~\cite{kubon2024}. The same study
showed that the radiodensity of the flap, measured in Hounsfield units (HU), predicts this
outcome: values below $91.2\%$ and $78.7\%$ of the initial HU indicated necrosis and the need
for artificial bone replacement, respectively~\cite{kubon2024}. In that protocol HU is sampled by
hand at three fixed points of the flap and three comparison points on the contralateral skull.
Evaluating the density of the \emph{entire} flap instead requires knowing exactly which voxels
belong to it.

Manual delineation of the defect is slow and reader-dependent. Automatic cranial implant design
has therefore received considerable attention, in particular through the AutoImplant
challenge~\cite{li2021autoimplant} and the SkullBreak/SkullFix datasets~\cite{kodym2021skullbreak},
where most methods learn to complete a defective skull from training
data~\cite{li2020baseline,wodzinski2022}. Mirroring and statistical shape models are the main
alternatives~\cite{chen2017mirror,fuessinger2018ssm} (\cref{sec:related}). Here we exploit a
different and often available source of information: a CT acquired \emph{before} the
craniectomy, for example during the initial emergency work-up. In this scan the patient's own
intact skull is visible. Using it as the design reference is not new in itself: P\"oppe et
al.~\cite{poppe2022springform} fused pre- and post-craniectomy CT to design moulding templates for
$16$ implants in $14$ patients, using semi-automatic segmentation and interactive modelling in
commercial software. What we address is the automation of this step and its quantitative
verification. After the pre- and post-operative scans are aligned, the defect is simply
the bone that was there before and is gone now. In practice this subtraction is complicated by
large differences in head position, gantry tilt, different fields of view, the scanner headrest,
post-operative soft-tissue changes and sub-millimetre misalignment. A naive implementation
therefore produces a defect that is dominated by artefacts (\cref{sec:results-clinical}).

\paragraph{Contributions.}
We present an automatic, training-free pipeline that recovers the craniectomy defect from paired
pre- and post-operative CT and converts it into a watertight implant model, with quantitative
verification on a phantom and a feasibility demonstration in one clinical case. Specifically:
\begin{itemize}
  \item A complete pipeline from two DICOM series to a watertight implant mesh in scanner
        coordinates, without manual segmentation or training data, including gantry-tilt correction
        and headrest removal (\cref{sec:methods}).
  \item A rigid registration designed for skulls with large defects. A global rotation search on
        coarse bone masks initialises mutual-information registration, and a second pass masks
        out the provisional defect.
  \item A morphological defect extraction (tolerance, opening, geodesic re-growth) that removes
        misalignment rims without eroding the true defect border. It is followed by explicit
        implant design rules.
  \item A synthetic CT head phantom with known ground truth that makes every stage measurable,
        together with ablations and a robustness study (\cref{sec:results-synthetic}).
  \item A feasibility demonstration on one clinical case, compared with our earlier
        deformable-registration approach (\cref{sec:results-clinical}).
\end{itemize}

\section{Related work and comparison with published methods}
\label{sec:related}

Published approaches to cranial implant design differ mainly in \emph{where the missing shape comes
from}. \Cref{tab:related} summarises the main families and places our two variants among them.

\paragraph{Mirroring.} The intact contralateral side is reflected across the mid-sagittal plane and
used as a template. Chen et al.~\cite{chen2017mirror} combined mirroring with surface fitting and
contour clipping in a computer-aided design tool. In a user study on one defect case, design time
dropped from $137.8\pm5$ to $26.7\pm2$~minutes compared with conventional software, with an
inter-rater overlap of $87.7\pm1.4\%$. No accuracy against a ground-truth skull was reported.
Mirroring requires a unilateral defect and assumes a symmetric skull. Our mirror variant
(\cref{sec:mirror}) belongs to this family but finds the symmetry plane automatically by registration.

\paragraph{Statistical shape models (SSMs).} A shape model learned from healthy skulls is fitted to
the remaining bone. Fuessinger et al.~\cite{fuessinger2018ssm} built an SSM of the cranial vault from
$131$ CT scans of unaffected adults and evaluated it on $31$ held-out scans with simulated defects.
Unlike mirroring, it also reconstructs bilateral defects. Li et al.~\cite{li2022ssm} proposed an
image-based SSM and reported that it is more robust than deep learning on large and complex
clinical defects.

\paragraph{Deep-learning shape completion.} Since the AutoImplant
challenges~\cite{li2021autoimplant,kodym2021skullbreak}, most work trains volumetric networks to
complete a defective skull, with defects usually simulated on healthy skulls. The organisers' 2020
baseline reached Dice $0.856$ and a Hausdorff distance of $5.18\mm$ on the SkullFix test
set~\cite{li2020baseline}. An extended version of the method that won all AutoImplant 2021
tasks~\cite{wodzinski2022} reports implant Dice $0.89$ (HD95 $1.60\mm$) on SkullBreak and $0.93$
(HD95 $1.47\mm$) on SkullFix. On the $11$ \emph{real} clinical defects of the same challenge,
measured against expert-designed implants, it reaches Dice $0.63$ (HD95 $6.32\mm$). These methods
need hundreds of training skulls (plus extensive augmentation), and they produce a statistically
plausible skull rather than the patient's own anatomy.

\paragraph{Pre-operative-scan registration (this work).} When a CT from before the craniectomy
exists, the missing shape does not have to be estimated: it can be read off the patient's own
intact skull. P\"oppe et al.~\cite{poppe2022springform} demonstrated the clinical value of this idea.
They fused the two scans in commercial planning software, segmented the bone semi-automatically, and
cut a mould and a defect ring interactively from the two skull models. These 3D-printed templates
were used to mould $16$ implants in $14$ patients, all of which were reported to fit well. Accuracy
was not quantified by overlap or surface distance. Our work is complementary: we extract the defect
and generate the implant model automatically, and we measure the accuracy of the individual steps on
a phantom with known ground truth. Unlike theirs, our implants have not been used clinically.

\begin{table}[t]
  \centering
  \caption{Comparison with published approaches to cranial defect reconstruction. Accuracy numbers
  are taken from the cited papers and were obtained on \emph{different} data, defect types and
  reference standards. They indicate the typical accuracy of each family but are not a head-to-head
  ranking (see text). DSC: Dice; HD95: 95th-percentile Hausdorff distance; HD: maximum Hausdorff
  distance.}
  \label{tab:related}
  \footnotesize
  \setlength{\tabcolsep}{3.5pt}
  \begin{tabular}{@{}L{2.8cm}L{2.3cm}L{2.3cm}L{1.9cm}L{5.4cm}@{}}
    \toprule
    Approach & Input & Training data & Defects & Reported accuracy (data set) \\
    \midrule
    Mirroring + surface fitting~\cite{chen2017mirror} & post-op CT, user interaction & none &
      unilateral & inter-rater overlap $87.7\%$; $26.7$\,min per design (1 case) \\
    Statistical shape model~\cite{fuessinger2018ssm,li2022ssm} & post-op CT & $131$ healthy skulls~\cite{fuessinger2018ssm} &
      uni- and bilateral & evaluated on $31$ scans with simulated defects~\cite{fuessinger2018ssm} \\
    Deep learning, AutoImplant 2020 baseline~\cite{li2020baseline} & post-op skull mask & SkullFix training set & simulated &
      DSC $0.856$, HD $5.18\mm$ (SkullFix test) \\
    Deep learning, AutoImplant 2021 winner~\cite{wodzinski2022} & post-op skull mask & SkullBreak, SkullFix, augmentation & simulated + real &
      DSC $0.89$/HD95 $1.60\mm$ (SkullBreak); $0.93$/$1.47\mm$ (SkullFix); $0.63$/$6.32\mm$ (11 real defects vs.\ expert implant) \\
    Pre-op CT fusion, 3D-printed templates~\cite{poppe2022springform} & pre- \emph{and} post-op CT, user interaction & none &
      uni- and bilateral & clinical fit reported as good (16 implants, 14 patients); no overlap or distance metrics \\
    \midrule
    \textbf{Ours, mirror variant} & post-op CT & none & unilateral &
      DSC $0.975$, HD95 $1.0\mm$ (phantom, 7 motions); $0.78$/$3.2\mm$ vs.\ our pre-op-based implant (1 clinical case) \\
    \textbf{Ours, pre-op registration} & pre- \emph{and} post-op CT & none & any (pre-op CT needed) &
      DSC $0.991$, HD95 $1.0\mm$ (phantom, 7 motions); intact-bone DSC $0.966$, HD95 $0.5\mm$ (1 clinical case) \\
    \bottomrule
  \end{tabular}
\end{table}

\paragraph{Interpreting the comparison.} The numbers in \cref{tab:related} cannot be ranked against
each other directly, for three reasons. First, the benchmarks measure different things: the
AutoImplant metrics compare a predicted implant with a reference implant, whereas our phantom
metrics compare the detected defect with the true removed bone. Second, the data differ:
binary skull masks with simulated defects, versus our CT-like phantom with head motion, a headrest
and noise. Third, the methods solve different problems. Shape-completion benchmarks such as
SkullBreak provide the complete skull only as ground truth, because their task is to
\emph{infer} it. In our setting that complete skull is an available \emph{input}, namely the
pre-operative scan, but it must first be registered across scans acquired days apart in different
positions. A fair head-to-head evaluation therefore requires clinical pre-/post-operative scan pairs
with an independent reference, which public benchmarks do not provide (\cref{sec:discussion}). What
the comparison does show is complementary: learning-based methods lose accuracy on real defects
(Dice $0.93\to0.63$ in~\cite{wodzinski2022}), because they must guess the missing shape. Our method
avoids that guess whenever a pre-operative scan exists, needs no training data, and falls back on
mirroring when one does not.

\section{Methods}
\label{sec:methods}

\begin{figure}[t]
  \centering
  \includegraphics[width=\textwidth]{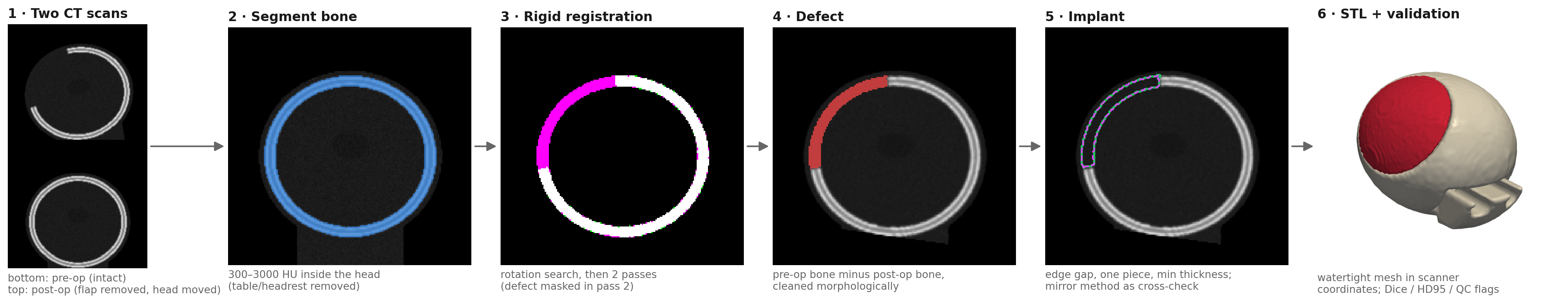}
  \caption{Pipeline overview on the synthetic phantom. (1)~Pre-operative (bottom) and
  post-operative (top) CT. The head has moved, and a flap has been removed on the patient's
  right. (2)~Bone segmentation inside the head mask. (3)~Rigid registration; magenta:
  pre-operative bone only, green: post-operative bone only, white: both. (4)~Extracted defect.
  (5)~Implant designs: pre-operative based (green), mirror based (magenta, dashed). (6)~Watertight
  implant mesh.}
  \label{fig:overview}
\end{figure}

\Cref{fig:overview} summarises the pipeline. The inputs are a pre-operative CT
$I_\mathrm{pre}$ and a post-operative CT $I_\mathrm{post}$. Once the two CT series are specified, the
pipeline runs without manual segmentation, landmarks or alignment. All operations use physical units.
Morphological operators with radius $r$ are implemented exactly through Euclidean distance
transforms~\cite{maurer2003edt}: dilation $\dil_r(X)=\{x:\operatorname{dist}(x,X)\le r\}$, erosion
$\ero_r$, opening $\gamma_r=\dil_r\circ\ero_r$ and closing $\varphi_r=\ero_r\circ\dil_r$.

\subsection{Loading, gantry-tilt correction and resampling}
\label{sec:loading}

The bone-kernel series is selected by an exact (case- and whitespace-insensitive) match of its
DICOM \texttt{SeriesDescription}, so that, for example, a non-contrast series is never confused
with its contrast-enhanced counterpart.

With a tilted gantry, slices are stacked along the table axis rather than along the slice
normal, so the voxel grid is sheared. Most toolkits assume an orthogonal grid and ignore this,
which distorts the skull by several millimetres at the vertex for tilts of $6$--$10^\circ$. Let
$\mathbf{r},\mathbf{c}$ be the row and column direction cosines, $\mathbf{n}=\mathbf{r}\times\mathbf{c}$ the
slice normal, and $\boldsymbol{\Delta}$ the mean difference of consecutive
\texttt{ImagePositionPatient} vectors. The spacing along the normal is
$s_n=\boldsymbol{\Delta}^\top\mathbf{n}$, and the in-plane shear is
$\mathbf{s}=\boldsymbol{\Delta}-s_n\mathbf{n}$. A true physical point $\mathbf{p}$ appears in the
orthogonal image at
\begin{equation}
  \mathbf{q} = A(\mathbf{p}-\mathbf{o})+\mathbf{o},\qquad
  A = I - \frac{\mathbf{s}\,\mathbf{n}^\top}{s_n},
  \label{eq:shear}
\end{equation}
with $\mathbf{o}$ the position of the first slice, and the tilt angle is
$\arctan(\|\mathbf{s}\|/s_n)$. Both scans are resampled through \cref{eq:shear} onto an
axis-aligned isotropic grid ($0.5\mm$ for clinical data) that keeps the original scanner (LPS)
coordinates. Outputs therefore overlay directly on the original DICOM in any viewer, e.g.\ 3D
Slicer~\cite{fedorov2012slicer}. The region actually covered by the acquisition is resampled the
same way into a field-of-view mask $F$, so that the empty corners of a tilted slab are never
mistaken for missing bone.

\subsection{Head and bone segmentation}
\label{sec:segmentation}

\begin{figure}[t]
  \centering
  \includegraphics[width=\textwidth]{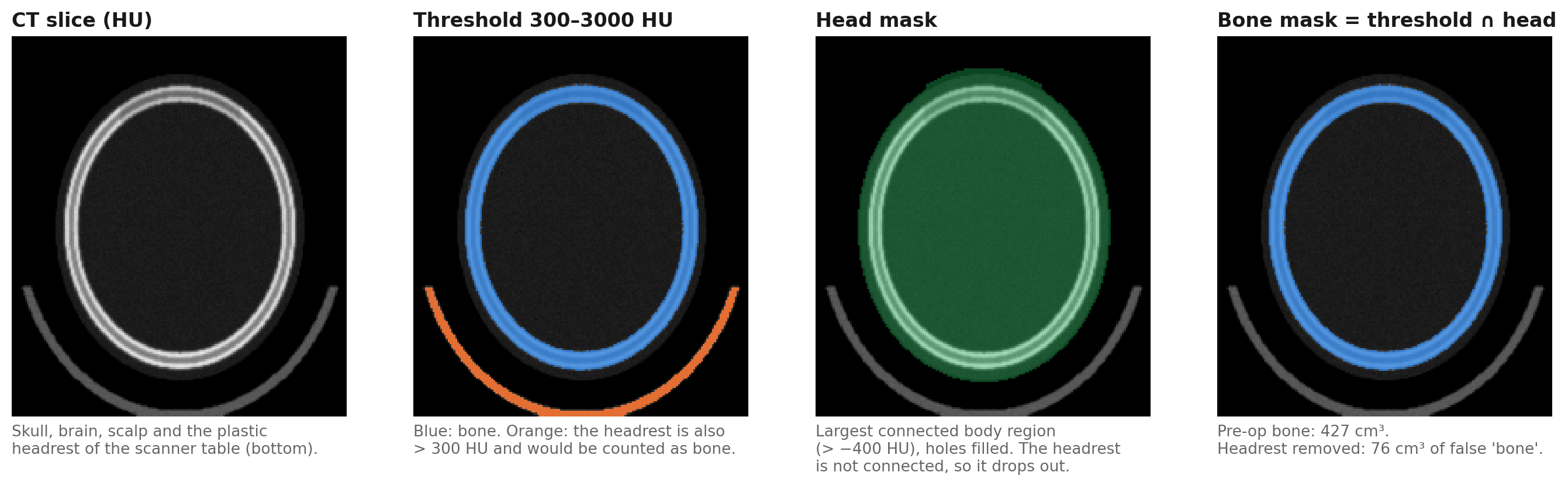}
  \caption{Segmentation (axial slice of the phantom). A plain $300$--$3000\,\mathrm{HU}$ threshold
  also selects the headrest (orange). The head mask, the largest connected body component, excludes
  it, so the bone mask contains only skull.}
  \label{fig:segmentation}
\end{figure}

The head mask $H$ is the largest 26-connected component of $\{I>-400\,\mathrm{HU}\}$, closed with
$\varphi_{2\mm}$ and hole-filled. Bone is
$B=\{300\le I\le 3000\,\mathrm{HU}\}\cap H$; values above $3000\,\mathrm{HU}$ are treated as metal.
Restricting bone to $H$ is essential, because the scanner headrest exceeds $300\,\mathrm{HU}$ but
is not connected to the head through tissue (\cref{fig:segmentation}).

\subsection{Robust rigid registration}
\label{sec:registration}

\begin{figure}[t]
  \centering
  \includegraphics[width=\textwidth]{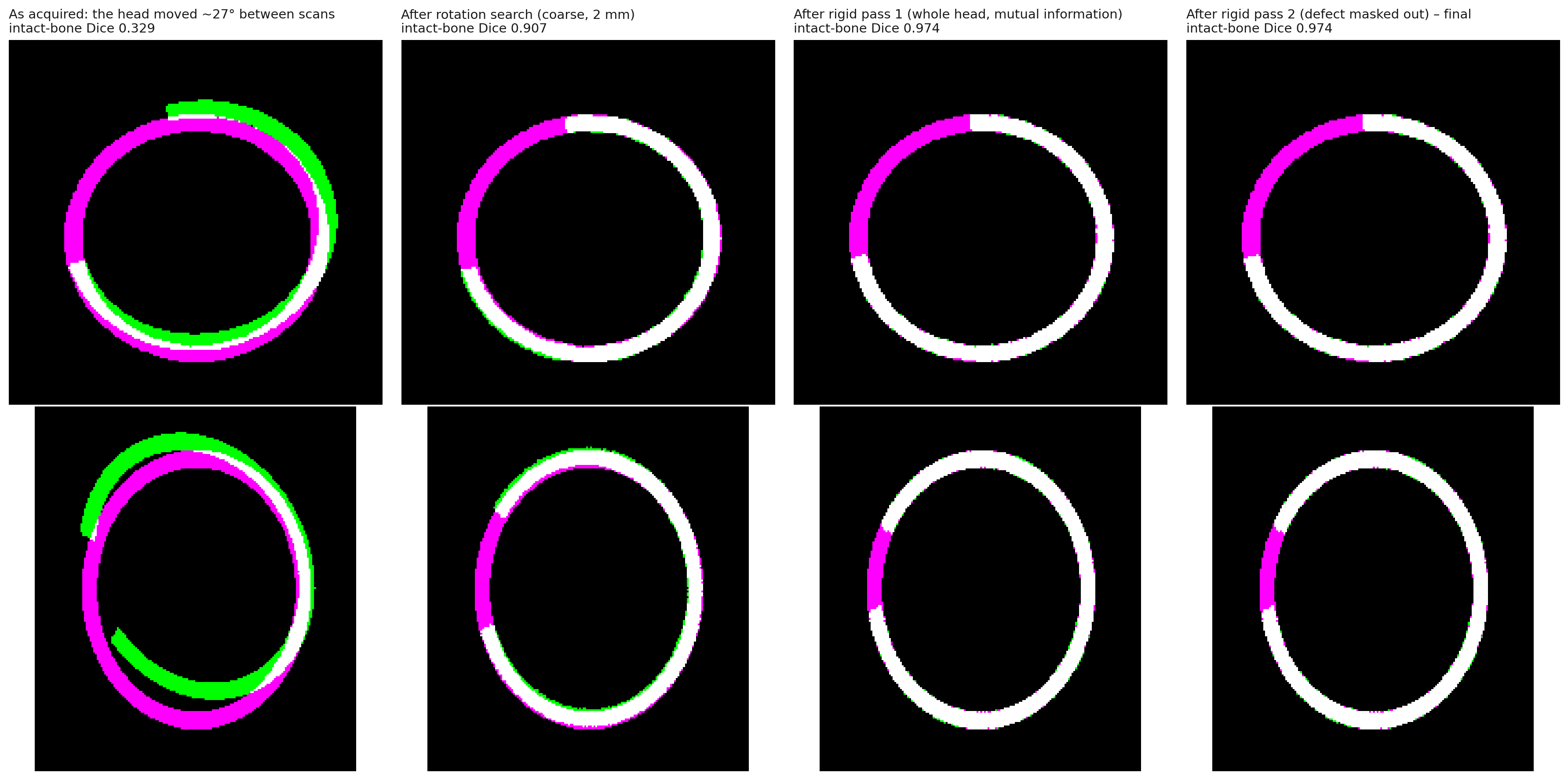}
  \caption{Registration stages on the phantom (top: coronal, bottom: axial). Magenta:
  pre-operative bone only; green: post-operative bone only; white: overlap. The magenta-only arc on
  the image left (patient's right) is the removed flap. Intact-bone Dice rises from $0.33$ (as
  acquired) to $0.91$ after the rotation search and $0.97$ after rigid refinement, before and after defect masking. These
  values are computed on the transformed bone masks outside the true defect, so they differ slightly from
  \cref{tab:synthetic}.}
  \label{fig:registration}
\end{figure}

The skull is rigid, so we estimate a rigid transform $T$ that maps the post-operative scan onto
the pre-operative scan. We deliberately avoid deformable registration such as
SyN~\cite{avants2008syn}: it can deform the bone around the defect and so shrink the very region
we want to measure. The registration has three stages (\cref{fig:registration}).

\begin{figure}[t]
  \centering
  \includegraphics[width=0.78\textwidth]{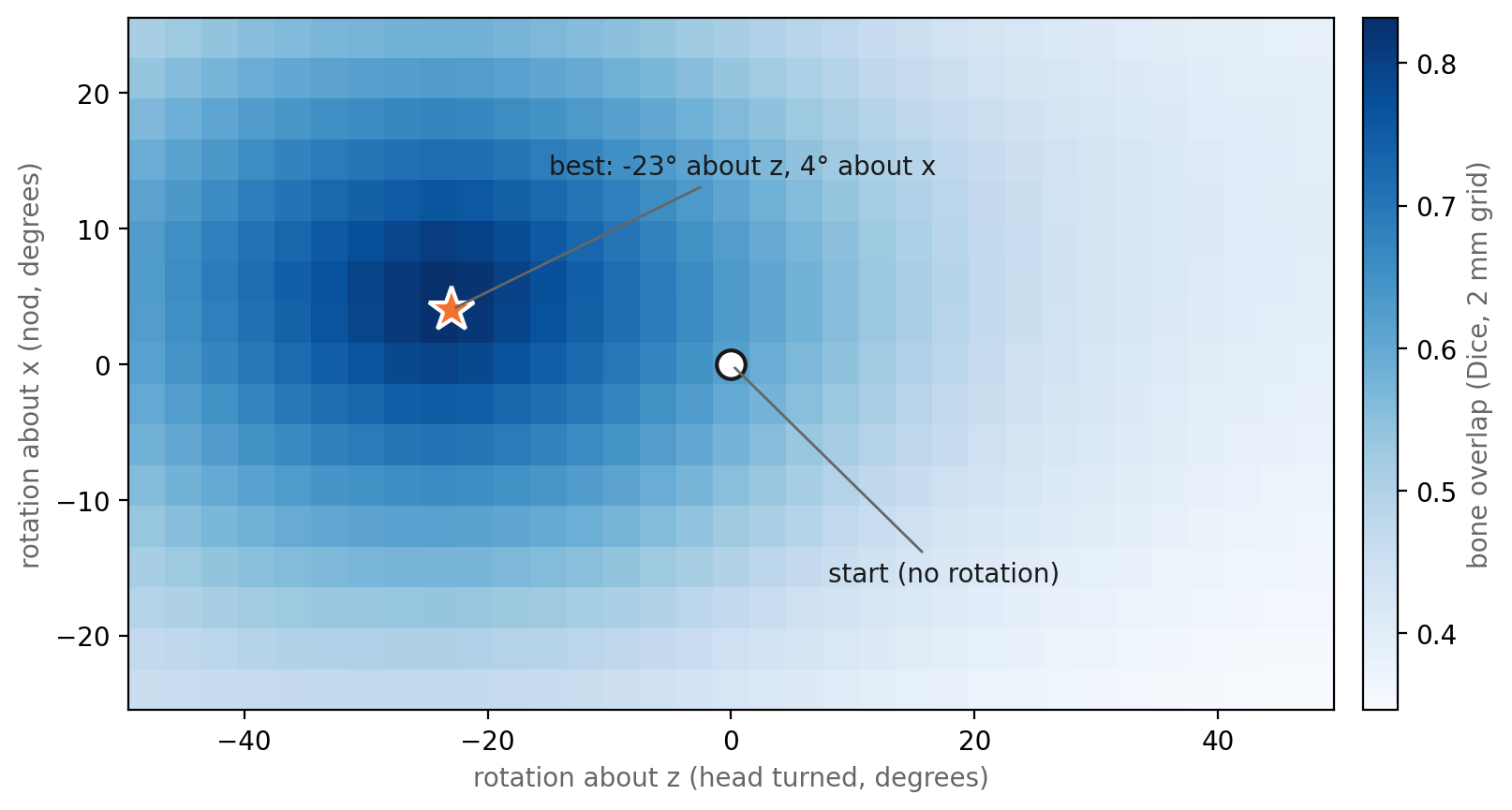}
  \caption{Global rotation search: bone overlap as a function of two of the three rotation angles
  (third fixed at its optimum) for the phantom with a $27.4^\circ$ head motion. The search finds the
  optimum (star) near the true rotation, although the scans start far from it (circle).}
  \label{fig:rotsearch}
\end{figure}

\paragraph{Initialisation and global rotation search.}
The translation is initialised by matching the centroids $\mathbf{c}_\mathrm{pre}$ and
$\mathbf{c}_\mathrm{post}$ of the top $100\mm$ of each head mask, which is robust to different
neck coverage. Gradient-based optimisers only find the nearest optimum, and a large head rotation
combined with a large defect can trap them. We therefore first evaluate rotations
$\boldsymbol{\theta}=(\theta_x,\theta_y,\theta_z)$ about $\mathbf{c}_\mathrm{pre}$ exhaustively on
bone masks downsampled to $2\mm$:
\begin{equation}
  \boldsymbol{\theta}^\star = \argmax_{\boldsymbol{\theta}\in\Theta}\;
  \mathrm{Dice}\!\left(B_\mathrm{pre},\; B_\mathrm{post}\circ T_{\boldsymbol{\theta}}\right),
\end{equation}
first on a coarse grid ($\pm30^\circ$, step $10^\circ$; $343$ candidates) and then on a fine grid
($\pm6^\circ$, step $3^\circ$; $125$ candidates) around the coarse optimum
(\cref{fig:rotsearch}).

\paragraph{Two-pass rigid registration.}
Starting from $T_{\boldsymbol{\theta}^\star}$, a rigid registration maximising Mattes mutual
information~\cite{mattes2003} is computed with ANTs~\cite{avants2011ants}. To make the images
insensitive to post-operative soft-tissue changes (swelling, a sunken scalp), they are clipped to
$[150,1500]\,\mathrm{HU}$ and set to zero outside the head. The first pass uses the whole head.
A provisional defect is then extracted (\cref{sec:defect}), dilated by $5\mm$ and excluded from
the fixed-image mask in a second pass. As a result, the hole in the post-operative skull can no
longer pull the alignment.

\subsection{Defect extraction}
\label{sec:defect}

\begin{figure}[t]
  \centering
  \includegraphics[width=\textwidth]{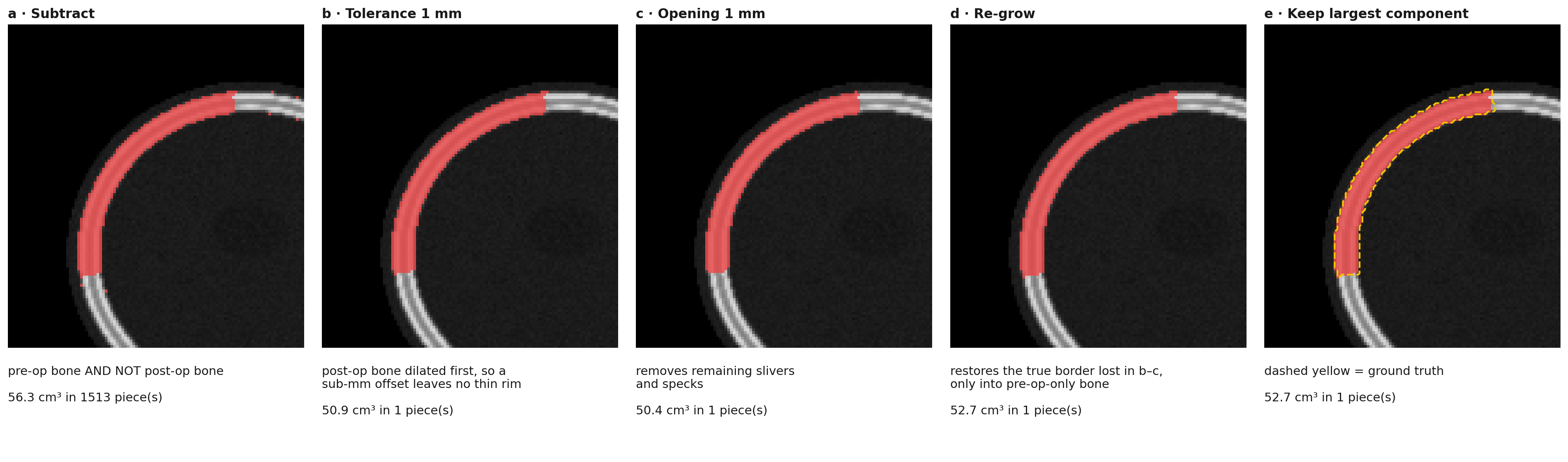}
  \caption{Defect extraction (coronal crop). (a)~Plain subtraction: more than $1500$ connected pieces.
  (b)~Subtraction after dilating post-operative bone by $1\mm$. (c)~Opening. (d)~Re-growth into
  pre-operative-only bone. (e)~Largest component (red) against the ground truth (dashed yellow),
  Dice $0.991$.}
  \label{fig:defect}
\end{figure}

Let $B_\mathrm{post}$ now denote the post-operative bone resampled with the final transform, and
let $V=F_\mathrm{pre}\cap T(F_\mathrm{post})$ be the region seen by both scans, with
$V'=\ero_{1\mm}(V)$. A voxel-wise difference $B_\mathrm{pre}\setminus B_\mathrm{post}$ contains the
defect, but also a thin rim along every bone surface caused by residual sub-millimetre
misalignment and partial-volume effects (\cref{fig:defect}a). With tolerance $\tau$ and opening
radius $\rho$ (both $1\mm$), we compute
\begin{align}
  D_0 &= B_\mathrm{pre}\setminus \dil_\tau(B_\mathrm{post}) \;\cap\; V', \\
  D_1 &= \gamma_\rho(D_0), \\
  D_2 &= \dil_{\tau+\rho}(D_1) \;\cap\; \bigl(B_\mathrm{pre}\setminus B_\mathrm{post}\bigr)\;\cap\; V'.
\end{align}
Dilating the post-operative bone before subtracting suppresses the rim ($D_0$), and the opening
removes the remaining slivers ($D_1$). The final re-growth restores the true border that the
first two steps removed, but only into bone that is present before surgery and absent after it
($D_2$). Finally, connected components smaller than $2\cmc$ are discarded and the largest one is
kept as the defect $D$. All components are reported for quality control.

\subsection{Implant design}
\label{sec:implant}

\begin{figure}[t]
  \centering
  \includegraphics[width=\textwidth]{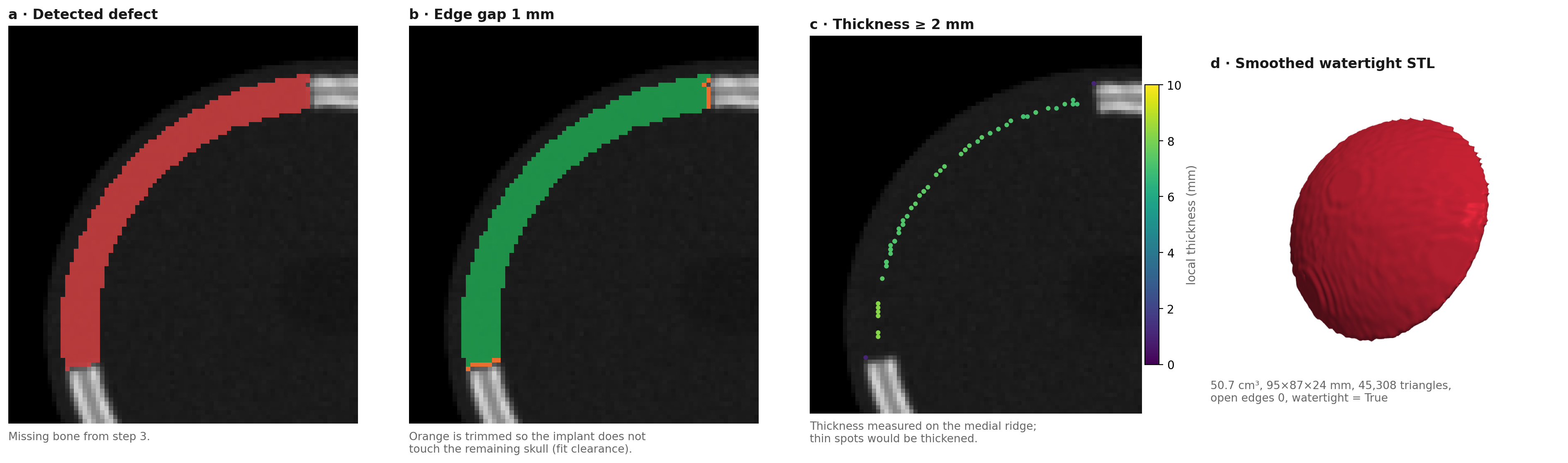}
  \caption{Implant design. (a)~Detected defect. (b)~Edge clearance: orange voxels are removed.
  (c)~Local thickness on the medial ridge. (d)~Resulting watertight mesh.}
  \label{fig:implant}
\end{figure}

The defect mask is turned into an implant by three rules (\cref{fig:implant}).
\emph{Edge clearance:} voxels within $g=1\mm$ of the remaining skull are removed,
$I_0 = D\setminus\dil_g(B_\mathrm{post})$, so that the implant can be inserted.
\emph{Single piece:} the largest component of $I_0$ is kept and its internal holes are filled.
\emph{Minimum thickness:} local thickness is evaluated on the medial ridge $R$ of the implant,
i.e.\ the voxels at which the Euclidean distance transform $E$ attains its $3\times3\times3$ local
maximum, as $t(\mathbf{x})=2E(\mathbf{x})-h$ with voxel size $h$. Ridge points with
$t<t_\mathrm{min}=2\mm$ that lie more than $3\mm$ from the clearance zone are dilated by
$t_\mathrm{min}/2$, without entering the clearance zone. Near the edge the implant necessarily
tapers, so ridge points there are not scored.

The mask is smoothed with a Gaussian ($\sigma=0.5\mm$), triangulated with marching
cubes~\cite{lorensen1987} and smoothed with $30$ Taubin iterations~\cite{taubin1995}, which avoids
the shrinkage of Laplacian smoothing. The mesh report contains volume, surface area, principal
extents and counts of open and non-manifold edges, so watertightness is verified rather than
assumed. The mesh is written as STL in pre-operative scanner coordinates, and, by applying $T$ to
its vertices, also in post-operative coordinates.

\subsection{Mirror reconstruction}
\label{sec:mirror}

\begin{figure}[t]
  \centering
  \includegraphics[width=\textwidth]{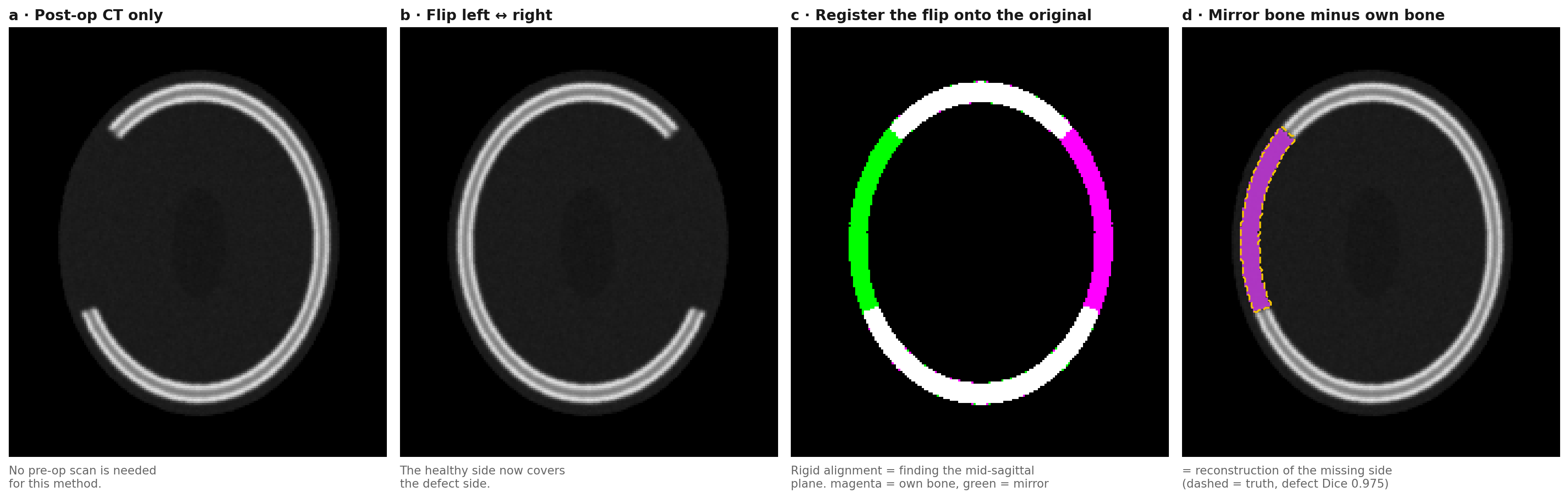}
  \caption{Mirror reconstruction from the post-operative scan alone (axial). (a)~Post-operative CT.
  (b)~Left--right flip. (c)~Flip registered onto the original (magenta: own bone only, green: mirrored
  bone only). (d)~Mirrored bone minus own bone (magenta) against the ground truth (dashed yellow).}
  \label{fig:mirror}
\end{figure}

When no pre-operative scan exists, or as an independent cross-check, the reference skull is
obtained from the patient's healthy side (\cref{fig:mirror}). The post-operative image is
mirrored about the central sagittal plane of the grid and rigidly registered back onto itself,
with the same two-pass scheme. This implicitly estimates the mid-sagittal plane even when the
head is not centred or is rotated. The mirrored bone then plays the role of $B_\mathrm{pre}$ in
\cref{sec:defect,sec:implant}.

\subsection{Validation metrics and quality control}
\label{sec:metrics}

Registration quality is measured on \emph{intact} bone only, in the region
$V\setminus\dil_{5\mm}(D)$, so that the defect itself is not counted as misalignment. We report
the Dice coefficient~\cite{dice1945}, the average symmetric surface distance (ASSD) and the 95th
percentile Hausdorff distance (HD95), taken as the larger of the two directed 95th
percentiles~\cite{taha2015metrics}. If paired anatomical landmarks are available, a target
registration error is computed as well. A case is automatically flagged if the intact-bone Dice
is below $0.85$, if HD95 exceeds $2\mm$, if a mesh is not watertight, or if more than $10\%$ of
the implant ridge is below the minimum thickness.

\subsection{Implementation}

The pipeline is written in Python, using ANTsPy~\cite{avants2011ants},
SimpleITK~\cite{lowekamp2013simpleitk}, SciPy~\cite{virtanen2020scipy},
scikit-image~\cite{vanderwalt2014skimage} and PyVista~\cite{sullivan2019pyvista}. All parameters
are set in a single configuration file, and the random seed of the metric sampling is fixed. A
fully deterministic single-threaded mode is also available.

\section{Experiments}
\label{sec:experiments}

\subsection{Synthetic phantom with known ground truth}
\label{sec:phantom}

On patient data the true defect and the true head motion are unknown. We therefore built a CT-like
head phantom on a $176\times200\times172$ grid with $1\mm$ voxels. The skull is an ellipsoidal shell
(semi-axes $62$, $76$, $58\mm$) with a thickness of $7\mm$. Its cortical tables are at
$1500\,\mathrm{HU}$ and its diploe at $700\,\mathrm{HU}$. The phantom also contains scalp, brain
($35\,\mathrm{HU}$), ventricles, a facial skeleton ($950\,\mathrm{HU}$), a neck with vertebral
column, and a curved headrest ($450\,\mathrm{HU}$) that is fixed in scanner coordinates. The images
are blurred ($\sigma=0.7$ voxels) and Gaussian noise ($\sigma=18\,\mathrm{HU}$) is added. The
phantom is left--right symmetric. In the post-operative scan, the skull inside a $46^\circ$ cone
pointing to the right, slightly anterior and superior, is replaced by soft tissue. This yields a
true defect of $53.7\cmc$. The head is moved by a known rigid motion, and the field of view starts
$26\mm$ higher than in the pre-operative scan. The ground-truth defect is the pre-operative bone
inside the flap cone.

The main experiment uses a $27.4^\circ$ rotation and a $13.6\mm$ translation, comparable to the
clinical case. For the robustness study we drew six additional motions, with rotations uniform in
$\pm10^\circ$, $\pm10^\circ$ and $\pm30^\circ$ about $x$, $y$ and $z$ and translations uniform in
$\pm10\mm$ per axis. Together with the main experiment this gives seven motions with total
rotations of $5.0$--$29.7^\circ$. We compare against two baselines: (a)~no registration, i.e.\ the
defect extraction of \cref{sec:defect} applied to the scans as acquired; and (b)~a single rigid
pass from the centroid initialisation, without the head mask and keeping all components
$\ge2\cmc$ instead of the largest.

\subsection{Clinical case}

We applied the pipeline to one clinical case: a pre-operative and a post-operative non-contrast
head CT acquired one day apart around a right-sided decompressive craniectomy. Both were
reconstructed with a bone kernel at $1\mm$ slice thickness, with in-plane resolutions of
$0.36$ and $0.39\mm$ and gantry tilts of $6.5^\circ$ and $10.0^\circ$. Processing used a
$0.5\mm$ grid ($\approx40$ million voxels per scan). We compare with the first version of our
pipeline, which used deformable SyN registration~\cite{avants2008syn}, a plain voxel-wise
subtraction and no head masking. As an independent plausibility reference we use the volume
of an explanted bone flap that was scanned separately ($\approx60\cmc$). Its correspondence to
this case is plausible from its size and shape but could not be confirmed from the image metadata,
so we use it only as a volume reference.

\section{Results}
\label{sec:results}

\subsection{Synthetic phantom}
\label{sec:results-synthetic}

\Cref{tab:synthetic} summarises the main experiment. The registration recovered the
$27.43^\circ$ motion to within $0.01^\circ$, and the mean error over all bone voxels was
$0.03\mm$. The defect was extracted as a single component with Dice $0.991$ and HD95 of $1\mm$,
i.e.\ one voxel. The designed implant agreed with an ideal implant, obtained by applying the same
design rules to the true defect, with Dice $0.990$ and a volume difference of $-1.7\%$. It
respected the edge clearance everywhere and was watertight. The mirror method, which used only
the post-operative scan, reached Dice $0.976$.

\begin{table}[t]
  \centering
  \caption{Synthetic phantom, main experiment ($27.4^\circ$ rotation, $13.6\mm$ translation; true
  defect $53.7\cmc$).}
  \label{tab:synthetic}
  \small
  \begin{tabular}{@{}ll@{}}
    \toprule
    Quantity & Result \\
    \midrule
    Registration error vs.\ true motion (mean / max over bone) & $0.03$ / $0.05\mm$ \\
    Recovered rotation (true) & $27.42^\circ$ ($27.43^\circ$) \\
    Intact-bone Dice / ASSD / HD95 & $0.980$ / $0.19\mm$ / $1.0\mm$ \\
    Defect Dice / HD95 / volume & $0.991$ / $1.0\mm$ / $52.7\cmc$ \\
    Number of defect components & $1$ \\
    Implant vs.\ ideal implant: Dice / volume difference & $0.990$ / $-1.7\%$ \\
    Implant mesh: extents / open edges / watertight & $95\times87\times24\mm$ / $0$ / yes \\
    Mirror method: defect Dice / HD95 & $0.976$ / $1.0\mm$ \\
    \bottomrule
  \end{tabular}
\end{table}

\begin{figure}[t]
  \centering
  \includegraphics[width=0.48\textwidth]{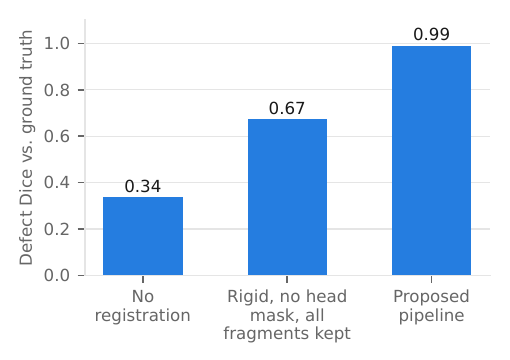}\hfill
  \includegraphics[width=0.48\textwidth]{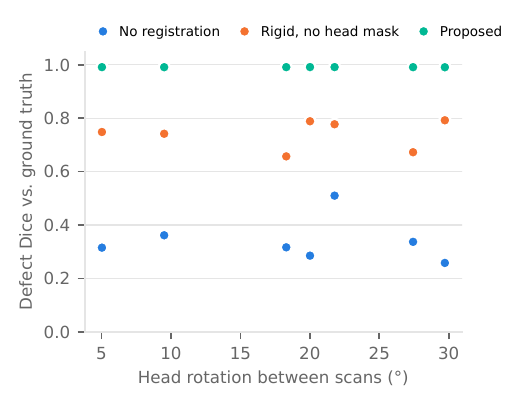}
  \caption{Left: defect Dice for the main experiment. Right: defect Dice for seven simulated head
  motions (one dot per simulated pre/post scan pair).}
  \label{fig:ablation-sweep}
\end{figure}

\Cref{fig:ablation-sweep} shows the ablation and the robustness study, and
\cref{tab:sweep} gives the corresponding statistics. Without registration, the subtraction mostly
reports the head motion (Dice $0.34\pm0.08$). With a rigid registration but without the head mask
and component selection (baseline b), the alignment itself was accurate ($0.16\mm$ error in the
main experiment). However, the headrest, which does not move with the head, and leftover fragments
enter the defect (Dice $0.74\pm0.06$, HD95 $>110\mm$). The full pipeline reached Dice
$0.991$ for all seven motions, with a registration error of at most $0.2\mm$.

\begin{table}[t]
  \centering
  \caption{Robustness over seven simulated head motions ($5.0$--$29.7^\circ$): defect accuracy,
  mean $\pm$ standard deviation, with the range in brackets. HD95 is limited by the $1\mm$ voxel
  size.}
  \label{tab:sweep}
  \small
  \begin{tabular}{@{}lcc@{}}
    \toprule
    Method & Defect Dice & Defect HD95 (mm) \\
    \midrule
    (a) No registration & $0.340\pm0.082$ \;[$0.258$, $0.510$] & $90.0\pm3.1$ \\
    (b) Rigid, no head mask, all fragments & $0.739\pm0.055$ \;[$0.657$, $0.792$] & $118.4\pm5.1$ \\
    Proposed pipeline & $0.991\pm0.000$ \;[$0.9905$, $0.9911$] & $1.0\pm0.0$ \\
    Mirror method (post-op scan only) & $0.975\pm0.001$ \;[$0.973$, $0.976$] & $1.0\pm0.0$ \\
    \bottomrule
  \end{tabular}
\end{table}

\subsection{Clinical case}
\label{sec:results-clinical}

\Cref{tab:clinical} lists the results. The rotation search and the rigid refinement recovered a
head rotation of $29.8^\circ$ between the scans. On intact bone the registered scans agreed
with Dice $0.966$, ASSD $0.26\mm$ and HD95 $0.5\mm$, i.e.\ one voxel of the $0.5\mm$ grid, and
no quality-control flag was raised. The defect was a single component of $71.8\cmc$ (all other
components ${<}0.01\cmc$) with extents of $65\times132\times88\mm$. This is consistent with the net
loss of bone between the scans within the common field of view ($66.2\cmc$). It is $\approx20\%$
larger than the separately scanned flap, which is expected: bone lost to the saw kerf and to edge
trimming is missing from the skull but not part of the flap. The implant ($68.7\cmc$,
$131\times101\times43\mm$) was watertight. Its median ridge thickness was $5.2\mm$ (5th percentile
$3.5\mm$), and the fraction of the ridge below $2\mm$ fell from $1.2\%$ to $0.3\%$ after the
thickness rule. Processing took $5.6$~minutes on a 12-core workstation.

The first, deformable version of the pipeline produced a defect of $130.8\cmc$, more than twice
the flap volume. It contained the headrest, fragments at the skull base and misalignment rims,
and was reported in a re-centred coordinate frame that did not overlay on the original images.
The mirror implant overlapped the pre-operative-based implant with Dice $0.78$ (HD95
$3.2\mm$) and was $29\%$ larger. This reflects the natural asymmetry of a real skull: when a
pre-operative scan exists it should be the reference, and the mirror result is a plausibility
check.

\begin{table}[t]
  \centering
  \caption{Clinical case: results of the proposed pipeline and of the earlier deformable approach.}
  \label{tab:clinical}
  \small
  \begin{tabular}{@{}lcc@{}}
    \toprule
    & Earlier version & Proposed \\
    \midrule
    Registration & deformable (SyN) & rigid (search + 2 passes) \\
    Recovered head rotation & -- & $29.8^\circ$ \\
    Intact-bone Dice / ASSD / HD95 & n/a$^{\dagger}$ & $0.966$ / $0.26\mm$ / $0.5\mm$ \\
    Defect volume & $130.8\cmc$ & $71.8\cmc$ \\
    Defect components & many$^{\ddagger}$ & $1$ \\
    Net bone loss pre $-$ post (common FOV) & -- & $66.2\cmc$ \\
    Scanned bone flap (volume reference) & \multicolumn{2}{c}{$\approx60\cmc$} \\
    Implant volume / extents & -- & $68.7\cmc$ / $131\times101\times43\mm$ \\
    Implant median / 5th-pct.\ thickness & -- & $5.2$ / $3.5\mm$ \\
    Implant mesh watertight & -- & yes (0 open edges) \\
    Mirror vs.\ pre-op implant: Dice / HD95 & -- & $0.78$ / $3.2\mm$ \\
    Output coordinates & re-centred & scanner (LPS) \\
    \bottomrule
  \end{tabular}\\[3pt]
  {\footnotesize $^{\dagger}$Only a total-overlap score including the defect was reported, which is
  not comparable. $^{\ddagger}$Including headrest and skull-base fragments.\par}
\end{table}

\section{Discussion}
\label{sec:discussion}

Pre-operative CT is a natural source of patient-specific shape information for cranioplasty, and its
clinical use has been demonstrated with interactive planning~\cite{poppe2022springform}. Our results
indicate that the defect can also be extracted automatically: once a few practical obstacles are
handled, a simple subtraction recovers it accurately on a phantom and plausibly in one clinical case. The relevant obstacles are large head motion,
gantry tilt, the headrest, the field of view, sub-millimetre misalignment and the defect itself
biasing the registration. Unlike learning-based shape completion~\cite{li2021autoimplant,wodzinski2022}, the
approach needs no training data. Because it reproduces the patient's own pre-operative anatomy
rather than a statistically plausible one, it is also directly interpretable
(\cref{sec:related}).

The ablations show where the accuracy comes from. On the phantom, the gradient-based rigid
registration converged even without the rotation search, and baseline~(b) failed only because of
the headrest and leftover fragments. The rotation search is therefore best seen as a safeguard:
it costs a few seconds and protects against the local optima that large tilts and
hemicraniectomies can create on real data, where we observed rotations of up to $30^\circ$.
Masking the defect in the second registration pass changed little on the phantom, where
post-operative soft tissue does not deform. It is intended for real scans with swelling or a
sunken scalp.

\paragraph{Limitations.} This work establishes technical feasibility, not clinical accuracy. The clinical evaluation is a single case, and its ground truth is
indirect: intact-bone overlap, net bone loss and a separately scanned flap whose pairing could not
be confirmed from metadata. The phantom is idealised: it has a smooth skull, no sutures, no metal
and no post-operative soft-tissue changes. Its high scores should therefore be read as a
verification of correctness, not as a prediction of clinical accuracy. A pre-operative scan is
required for the main method. The mirror fallback is limited by the asymmetry of the skull
(Dice $0.78$ against the pre-operative-based implant on the clinical case). We do not provide a
head-to-head comparison with learning-based methods on shared data; the literature comparison in
\cref{tab:related} is indicative only. Metal artefacts from
fixation plates are only handled by thresholding. The implant geometry has not been
manufactured or assessed by surgeons, and the software is not a certified medical device.

\paragraph{Future work.} We plan four directions.
\begin{enumerate}
  \item \emph{Clinical accuracy.} The main open question is accuracy on real patients. A clinical
        validation is in preparation with our clinical partner, and its results will be reported
        separately. We will process further pre-/post-operative pairs and measure the detected defect against independent
        references: a surface-level fit of separately scanned bone flaps into the defect (already
        implemented), paired anatomical landmarks, and expert segmentations.
  \item \emph{Head-to-head comparison with published methods.} The comparison in
        \cref{tab:related} is taken from the literature and is indicative only. We will run the mirror
        variant on the public SkullBreak/SkullFix benchmarks~\cite{kodym2021skullbreak}, which need no
        pre-operative scan, to compare it directly with learning-based
        methods~\cite{li2020baseline,wodzinski2022}. Conversely, our pre-/post-operative pairs provide
        something these benchmarks lack: a \emph{real} defect with the patient's own pre-operative skull
        as ground truth. On these pairs we will evaluate post-operative-only methods (mirroring with
        surface fitting~\cite{chen2017mirror}, statistical shape models~\cite{fuessinger2018ssm,li2022ssm}
        and deep-learning shape completion) against the same reference. This tests on clinical
        anatomy whether avoiding the shape estimate, as our pre-operative approach does, translates into
        a more accurate implant.
  \item \emph{Adapting a foundation model to our data.} Many patients have no pre-operative CT. We
        will therefore fine-tune a pretrained 3D radiology foundation model, such as
        nnFoundation~\cite{harsy2026nnfoundation} (pretrained on $2.1$ million CT, MRI and PET volumes), to
        predict the defect and the implant from the post-operative scan alone. Our registration pipeline
        can supply the training labels automatically. Every pre-/post-operative pair yields a defect mask
        and an implant derived from the patient's own anatomy, without manual annotation. A
        foundation model is a better starting point for the small clinical data sets available here
        than training from scratch. Its predictions can then be benchmarked against the pre-operative
        reference and against the mirror and shape-completion methods above.
  \item \emph{Whole-flap density analysis.} Building on the defect mask, we will register the
        re-implanted flap in follow-up scans and evaluate its HU over every voxel, rather than at six
        points. This allows the necrosis thresholds of~\cite{kubon2024} to be applied to the whole flap.
\end{enumerate}

\section{Conclusion}

We presented an automatic, training-free pipeline that recovers the craniectomy defect from paired
pre- and post-operative CT and converts it into a watertight implant model in scanner coordinates. A symmetry-based reconstruction serves as cross-check and fallback.
On a synthetic phantom with known ground truth, the defect was recovered with Dice $0.991$ across
head motions of up to $30^\circ$. On a clinical case, the pipeline produced a single plausible
defect where our earlier deformable approach had produced one contaminated by artefacts. This
demonstrates feasibility; clinical accuracy remains to be established on a larger patient cohort with
independent references, in a validation that is in preparation with our clinical partner.

\section*{Ethics statement}
This study is a retrospective technical evaluation. No patient data are published: no clinical
images, scans, surface models or identifying information are included in this article. For the
clinical case, only aggregate quantitative measurements
(volumes, distances and overlap scores) are reported. All images and figures were generated from a
synthetic head phantom.

\bibliographystyle{unsrtnat}
\bibliography{references}

\end{document}